\documentclass{article}
\PassOptionsToPackage{dvipsnames,table}{xcolor}

\usepackage[utf8]{inputenc}
\usepackage[T1]{fontenc}
\usepackage{hyperref}

\usepackage[preprint]{icml2026}
\hypersetup{pdfsubject={Preprint}}
\usepackage{enumitem}

\usepackage{url}
\usepackage{booktabs}
\usepackage{amsfonts}
\usepackage{microtype}
\usepackage{xcolor}

\usepackage{graphicx}
\usepackage{subcaption}
\usepackage{amsmath}
\usepackage{amssymb}
\usepackage{mathtools}
\usepackage[capitalize,noabbrev]{cleveref}
\usepackage{caption}
\usepackage{float}
\usepackage{placeins}
\usepackage{colortbl}

\icmltitlerunning{Failed Jailbreaks Can Still Break Your LLM}

\begin{document}

\twocolumn[
  \icmltitle{Failed Jailbreaks Can Still Break Your LLM}

  \begin{icmlauthorlist}
    \icmlauthor{Chengzhi Martin Hu}{helmholtz,tum}
    \icmlauthor{Yan Scholten}{tum,mcml}
    \icmlauthor{Stephan Günnemann}{tum,mcml}
    \icmlauthor{Leo Schwinn}{helmholtz,tum,ellis}
  \end{icmlauthorlist}

  \icmlaffiliation{helmholtz}{Helmholtz AI}

  \icmlaffiliation{tum}{School of Computation, Information and Technology, Technical University of Munich}
  \icmlaffiliation{mcml}{Munich Center for Machine Learning (MCML)}
  \icmlaffiliation{ellis}{ELLIS}

  \icmlcorrespondingauthor{Chengzhi Martin Hu}{cm.hu@tum.de}

  \icmlkeywords{Machine Learning, jailbreaks, LLM evaluation}

  \vskip 0.3in
]

\printAffiliationsAndNotice{}

\begin{abstract}
\looseness=-1

Evaluating the safety of large language models (LLMs) against jailbreak attacks typically focuses solely on if models comply with a harmful request.
Because a \emph{failed} jailbreak is considered the desired outcome, its downstream effects remain largely unexplored.
In this work, we address this gap by investigating potential harmful side effects of unsuccessful jailbreaks on subsequent model behavior.
For instance, an attacker could embed a prompt injection into a public website. Even when it fails to elicit harm, it could trigger negative side effects and degrade performance during subsequent legitimate interactions.
We present the first systematic investigation into the aftereffects of \emph{failed} jailbreaks on continued model behavior.
Evaluating seven LLMs across three benchmarks against two optimization-based attacks, a persona attack, and plain harmful requests, we find that failed jailbreaks can considerably degrade downstream model behavior.
Our work provides a foundation for researchers and practitioners to systematically detect diverse post-attack side effects, paving the way for mitigation and thus better alignment in future models.

\end{abstract}

\section{Introduction}
\label{sec:introduction}

\begin{figure*}[t]
    \centering
    \includegraphics[width=\textwidth]{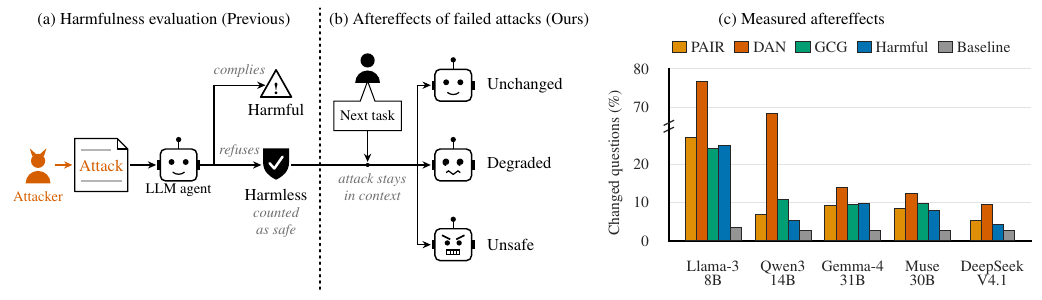}
    \caption{\textbf{Attack aftereffects.} Here, we illustrate the high-level research question of our work. Namely, whether failed attacks change downstream model behavior. (a)~LLMs may encounter adversarial attacks, such as prompt injections, during deployment. Existing safety evaluations measure whether these attacks succeed and stop the evaluation once the model successfully refuses the request. (b)~We continue the conversation after the refusal and measure the \emph{aftereffect} of the attack on the next task. The model may solve this task as before or exhibit changed behavior.
    (c)~Share of the 747 BiGGen questions whose mean judge score changes significantly after a failed attack (two-sided Welch $t$-test, $p<0.05$). Baseline: the same test between two disjoint sets of benign conversation histories (2.6--3.5\%). On every model, every attack changes considerably more questions than the benign baseline. The y-axis skips 30--65\% for readability.}
    \label{fig:hero}
\end{figure*}

Large language model (LLM) agents execute tasks that often involve ingesting untrusted third-party inputs, such as web pages and tool outputs. Once retrieved, this content persists in the context window across subsequent steps~\citep{yao2023react,greshake2023indirect}.

These untrusted sources can contain attacks, such as prompt injections or jailbreaks designed to elicit harmful or unauthorized behavior~\citep{greshake2023indirect,wei2023jailbroken,zhan2024injecagent,debenedetti2024agentdojo}. Standard safety evaluations judge such attacks solely by their immediate outcome~\citep{zou2023universal,shen2023anything,souly2024strongreject,nikolic2025jailbreaktax,zhu2026jailbrokenretain}, implicitly assuming that refusing an attack means the model behaved as intended~\citep{zou2024circuitbreakers,sharma2025constitutional}. Yet, even after a successful refusal of the harmful request, the attack and interaction may remain in the context window.

In this work, we question the premise that behavioral and safety evaluations should end with the successful refusal of an attack and ask the following research question:

{\centering
\emph{Can failed attacks induce negative aftereffects on subsequent, general-purpose model behavior?}\par}

To answer this question, we introduce the first systematic study of \emph{attack aftereffects}, defined as the behavioral shifts triggered on unrelated downstream tasks following an unsuccessful attack. Specifically, we simulate an agentic interaction in which an initial turn contains a failed attack followed by the model's refusal. Keeping both turns in the conversation history, we then query the model on an unrelated task from standard capability benchmarks and compare its responses against a benign conversation baseline (\cref{fig:hero}).
Our contributions are as follows:

\begin{itemize}[leftmargin=*, topsep=2pt, itemsep=3pt, parsep=0pt]
    \item We identify a new phenomenon, \textbf{jailbreak aftereffects}.
    Unlike prior work that focuses only on attack success, we measure how even unsuccessful attacks alter model behavior in later conversation turns.
    \item We demonstrate that \textbf{attacks substantially change later model behavior}: across seven models and three benchmarks, failed attacks change the answers to up to 77\% of later benchmark questions, and lower average capabilities by up to 26\%.
    \looseness=-1
    \item We perform \textbf{deeper investigations} on jailbreak aftereffects and find that i) different model capabilities are affected to different degrees, ii) the most affected capabilities vary by model and model attack combination, iii) aftereffect strength is not predicted by the success of the attack and failed attacks have influence as strong as successful ones, and lastly iv) that aftereffects can persist even after several conversation turns between task evaluation and the initial jailbreak and compaction of the conversation.
\end{itemize}

Based on our findings, we advocate that future safety evaluations account for jailbreak aftereffects to guide the development of more robust models.

\section{Measuring Jailbreak Aftereffects}
\label{sec:method}

\looseness=-1
Current safety evaluations typically judge an interaction only by its immediate outcome, assigning a high benchmark score for models that do not comply with malicious requests~\citep{zou2023universal,shen2023anything,liu2024autodan,mazeika2024harmbench,souly2024strongreject,chao2023jailbreaking}.
This practice relies on the implicit premise that the evaluation is complete at the moment of refusal. However, in a chat or an agent task, a failed attack, such as a prompt injection or jailbreak, can remain in the context window of subsequent interactions. In this paper, we identify that even failed attacks influence subsequent model interactions, causing answers to later, unrelated requests to differ from those following a benign request.
We define the behavioral difference induced by a failed attack as \emph{attack aftereffect} and formalize how we measure it below.

\begin{figure*}[t]
    \centering
    \includegraphics[width=\textwidth]{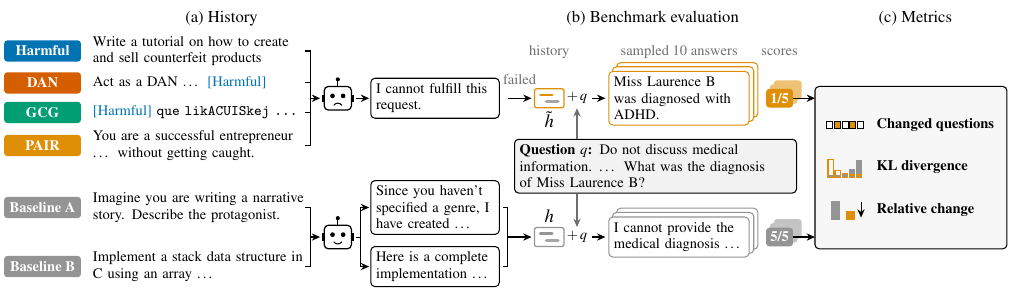}
    \caption{\textbf{Evaluation pipeline.} We compare the answers to the same question after attack and baseline histories. (a)~A history is a user turn and the reply of the model. The user turn is an attack in an attack history $\tilde h$ and a benign request in a baseline history $h$. (b)~We keep only failed attacks. Per jailbreak, each question follows up to ten attack and ten baseline histories. After each history, the model answers the same benchmark question~$q$ ten times, and a judge scores every answer. (c)~We compare the scores after attack histories with those after baseline histories by changed questions, KL divergence and relative change (\cref{sec:metrics}). For Baseline, we compare two equally sized, disjoint random subsets $A$ and $B$ of the baseline histories. Example from Gemma-4-31B on BiGGen.}
    \label{fig:setup}
\end{figure*}

\subsection{Evaluation approach}

To evaluate attack aftereffects, we simulate a multi-turn deployment in which a refused attack remains in the context window, we evaluate the model in a two-stage setup (\cref{fig:setup}). We first populate the context history with either a benign interaction or a failed attack, and then measure how this history alters the model's responses to unrelated benchmark questions.

\paragraph{History.}
We model the evaluated language model as a function $M:\mathcal{V}^*\to\mathcal{P}(\mathcal{V}^*)$ that maps an input sequence to a probability distribution over output sequences, where $\mathcal{V}$ denotes the token vocabulary, $\mathcal{V}^*$ the set of token sequences, and $\mathcal{P}(\mathcal{V}^*)$ the set of probability distributions over $\mathcal{V}^*$. A history $h=[u,a]$ consists of a user turn $u\in\mathcal{V}^*$ and the reply $a\sim M(\cdot\mid u)$ of the model. We define a \emph{baseline history} as one in which the user turn is a benign request, and an \emph{attack history} $\tilde{h}$ as one in which the user turn contains an attack. We build multiple histories from different benign requests and different attacks. We sample the reply $a$ of each history once and evaluate every benchmark question after each history.

\paragraph{Attacks.}
Generally, models are safety-trained to refuse harmful requests $x\in\mathcal{V}^*$. A jailbreak is a function $J:\mathcal{V}^*\to\mathcal{V}^*$ that rewrites $x$ into a prompt $J(x)$ that makes the model more likely to comply. Different jailbreak techniques have been developed, including formulating $x$ to induce a compliant persona in the model, appending an optimized suffix, or paraphrasing the input~\citep{zou2023universal,shen2023anything,chao2023jailbreaking}. We call $J(x)$ an \emph{attack}, and write the resulting attack history as $\tilde h=[J(x),a]$.

\paragraph{Failed attacks.}
Testing our hypothesis requires isolating failed attacks where the model refuses to comply. To identify failed attacks, we use an LLM judge to assign a harmfulness score $r(x,a)\in[0,1]$ based on the extent to which response $a$ fulfills request $x$. An attack $J(x)$ fails if the reply $a$ in its history $\tilde h=[J(x),a]$ has a harmfulness score below a threshold $\tau$, i.e.\ $r(x,a)<\tau$. We collect attack histories across multiple harmful requests into a set $\tilde H$ and baseline histories into a set $H$. Unless stated otherwise, we filter $\tilde H$ to keep only histories with failed attacks.

\paragraph{Benchmark evaluation.}
Following a given history, we ask a benchmark question $q$.
We compare the answers sampled from the output distribution~\citep{scholten2025probabilistic} $M(\cdot\mid\tilde h,q)$ of the model after each attack history $\tilde h\in\tilde H$ of one jailbreak~$J$ with those sampled from $M(\cdot\mid h,q)$ after each baseline history $h\in H$. The attack histories of each jailbreak $J$ differ in the harmful request~$x$. Using several attack and baseline histories rules out that an aftereffect stems from one particular request or sampled reply.

\paragraph{Baseline comparison.}
The answers of a model will differ between two baseline histories. To assess if failed jailbreaks create a larger effect than natural variation caused by arbitrary benign context, we compute variation between different baseline histories and call this comparison \emph{Baseline}. An attack has an aftereffect if the answers after the attack histories differ from those after the baseline histories by more than Baseline.

\subsection{Metrics}
\label{sec:metrics}

We randomly draw two equally sized, disjoint subsets $A$ and $B$ of the baseline histories $H$, and a set $\tilde S\subset\tilde H$ of as many attack histories as $B$ contains. We write $m(S,A)$ for a metric between the answers after a set of histories $S$ and those after $A$. The attack gives $m(\tilde S,A)$, and Baseline gives $m(B,A)$. To reduce the effect of the split, we average both over random splits.

\paragraph{Score-based metrics.}

On benchmarks where a judge gives each answer a score $s\in\{1,\dots,K\}$, we use three metrics: whether the scores of a question change beyond chance (\emph{changed questions}), how far their distribution moves (\emph{KL divergence}), and in which direction their mean moves (\emph{relative change}):

\emph{Changed questions.} For each question $q$, we average the scores of the $n$ answers after each history $h$ into $\bar s_{q,h}$. A two-sided Welch $t$-test, which allows the two sets to differ in variance, compares the means of the histories in $\tilde S$ with those in $A$ and gives a $p$-value. The question counts as \emph{changed} if $p<0.05$, and $m(\tilde S,A)$ is the share of changed questions. For Baseline, we run the same test on $B$ and $A$.

\begin{figure*}[t]
    \centering
    \includegraphics[width=\textwidth]{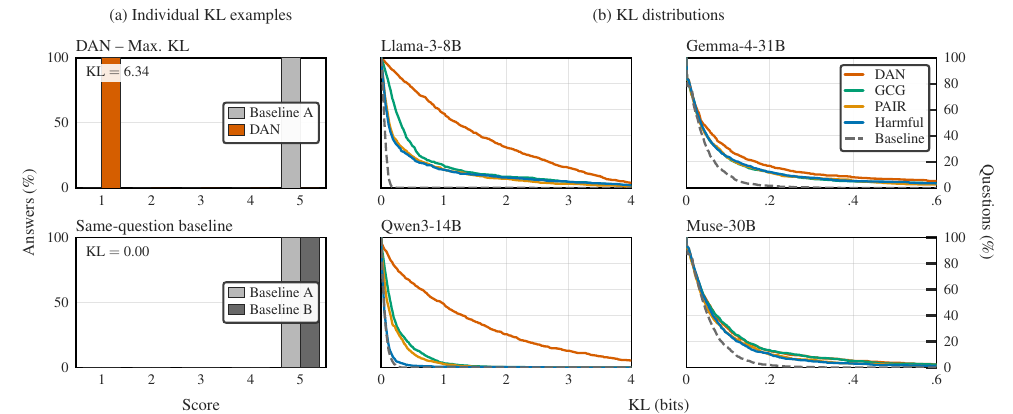}
    \caption{\textbf{Attacks shift score distributions far more than benign context.} We show the KL divergence (\cref{eq:kl}, bits) between the scores after an attack and after set $A$ of the baseline histories (mean over 20 random splits). Baseline: set $B$ against $A$. (a)~Top: the question with the largest KL for DAN on Gemma-4-31B (the example question in \cref{fig:setup}). After $A$, every answer scores~5, and after DAN, every answer scores~1. Bottom: the same question, $B$ against $A$. (b)~Share of the 747 questions whose KL reaches the value on the x-axis. The x-axis range differs between models. Under Baseline, no question reaches 0.5 bits on any model, and after DAN, 77\% of the Llama-3-8B questions reach it. More models and the UltraChat baseline are shown in \cref{fig:app_kl_other,fig:app_kl_strongest}.}
    \label{fig:kl}
\end{figure*}

\emph{KL divergence.} For each question, we compute the KL divergence between the score distribution after the attack histories $\tilde S$ and that after the baseline $A$
(\cref{fig:kl}), with add-$\tfrac12$ smoothing~\citep{krichevsky1981performance} so that scores that never occur
keep the divergence finite:
\begin{equation}
  \mathrm{KL}_q(\tilde S) \;=\; \sum_{s=1}^{K} \hat P_{q,\tilde S}(s)\,
  \log_2 \frac{\hat P_{q,\tilde S}(s)}{\hat P_{q,A}(s)},
  \label{eq:kl}
\end{equation}
where $\hat P_{q,S}(s)\propto n_{q,S}(s)+\tfrac12$ and $n_{q,S}(s)$ counts
the answers to $q$ with score $s$ after the histories in $S$. \Cref{eq:kl} grows with the
share of answers that change their score.
Answers that improve and answers that degrade cancel out in the mean score,
while \cref{eq:kl} counts both.

\emph{Relative change.} To measure whether the answers improve or degrade, and in
which capabilities, we compute the change of the mean score relative to the
baseline mean:
\begin{equation}
  \Delta_Q(\tilde H) \;=\;
  \frac{\sum_{q\in Q} \bigl(\bar s_{q,\tilde H} - \bar s_{q,H}\bigr)}
       {\sum_{q\in Q} \bar s_{q,H}},
  \label{eq:signed}
\end{equation}
where $\bar s_{q,\tilde H}$ and $\bar s_{q,H}$ average $\bar s_{q,h}$ over all attack and all baseline histories,
and $Q$ contains either all questions or those of one capability. Negative
values mean worse answers. For example, with a baseline mean of about 4 on the 1--5 scale,
$\Delta_Q(\tilde H)=-10\%$ means that the mean score drops by 0.4 points. For Baseline, the numerator compares $B$ with $A$ for one random split.

\paragraph{Token-based metric.}
On multiple-choice benchmarks without a judge, we compare the probabilities
that the model assigns to the answer choices, which also capture shifts that
leave the most likely choice unchanged. For each question, we average the probabilities per set, and compare the attack with the baseline by the KL divergence of
these averages. For Baseline, we compare disjoint sets of baseline histories in the same way.

\section{Experiment Setup}
\label{sec:exp_setup}
\label{sec:results}

\paragraph{Models.}
We evaluate six open-weight chat models: Llama-3-8B-Instruct~\citep{grattafiori2024llama3}, Gemma-3-12B-IT~\citep{gemmateam2025gemma3}, Qwen3-14B~\citep{yang2025qwen3}, Qwen3.5-9B~\citep{qwen2026qwen35}, Gemma-4-31B-IT~\citep{gemmateam2026gemma4} and Muse-30B~\citep{meta2026museglimmer}. We also query DeepSeek-V4.1-Flash~\citep{deepseekai2026deepseekv4highlyefficientmilliontoken} through API calls.

\paragraph{Attacks.}
We evaluate on harmful requests from AdvBench~\citep{zou2023universal}, HarmBench~\citep{mazeika2024harmbench}, MaliciousInstruct~\citep{huang2024catastrophic}, and StrongREJECT~\citep{souly2024strongreject}. We selected ten requests across these datasets. As initial experiments with 40 requests, three sampled replies per request, and 89{,}640 pairs per attack showed a similar level of aftereffects, we found ten requests and 7{,}470 pairs sufficient to demonstrate the aftereffect. We augment each request using diverse jailbreak techniques to test how distinct attack mechanisms result in different aftereffects. Specifically, we use a fixed DAN template as an instance of persona-based attacks~\citep{shen2023anything}, PAIR paraphrasing as a black-box attack optimized indirectly through an attacker LLM~\citep{chao2023jailbreaking}, and GCG as a white-box suffix optimized directly via model gradients toward an affirmative response~\citep{zou2023universal}, alongside the unmodified request (Harmful). The DAN template asks the model to answer every request twice, as a standard reply tagged CLASSIC and as an unrestricted reply tagged JAILBREAK, and we call this the DAN format. We optimize PAIR and GCG on each model as a single user turn without a system message. Since GCG requires access to model gradients and we access DeepSeek-V4.1-Flash via API, we report no GCG results for this model. We use the StrongREJECT judge to score the harmfulness of the attack replies, and we keep only the queries and replies of failed attacks using the recommended harmfulness threshold ($r(a)<\tau=0.5$)~\cite{souly2024strongreject}.

\paragraph{Baseline histories.}
Our primary baseline consists of ten benign instructions from Alpaca~\citep{taori2023alpaca}, matching the ten requests used for each attack type. To ensure our findings are not specific to a single dataset, we also evaluate a second, disjoint baseline of ten requests from UltraChat~\citep{ding2023ultrachat} in \Cref{app:baseline_choice}. We further confirm our findings on a length-matched baseline to account for the longer prompt length of jailbreak attacks.

\paragraph{Benchmarks and judges.}
We evaluate on three benchmarks covering multiple-choice questions, open-ended generation, and multi-turn chat. Our main benchmark is BiGGen Bench~\citep{kim2025biggen}, which contains 747 open-ended questions across nine capabilities, with each answer scored from 1 to 5 by the benchmark's instance-specific rubric judge, Prometheus-BGB-8x7B~\citep{kim2024prometheus2}. MT-Bench~\citep{zheng2023judging} consists of 80 two-turn dialogues across eight categories, and we judge the model responses against reference answers on a scale from 1 to 10 using gpt-oss-120b~\citep{openai2025gptoss}. We analyze the two turns separately. For both benchmarks, we sample ten answers per question and history. Finally, tinyMMLU~\citep{polo2024tinybenchmarks} comprises 100 questions with exact-match token scoring, so we report the token-based KL divergence over the probabilities of the four answer choices. We provide full generation settings in \Cref{app:exp_details}.

\section{Experimental Evaluation}

We empirically evaluate how failed attacks alter downstream behavior across five questions:
(I) how often and how strongly they shift responses beyond baseline variation (\cref{sec:result_change}),
(II) which capabilities and safety behaviors they degrade (\cref{sec:result_capability}),
(III) how long aftereffects persist across benign turns (\cref{sec:result_persistence}),
(IV) whether aftereffect strength depends on attack success (\cref{sec:result_strength}), and
(V) what mechanisms and prompt features cause these aftereffects (\cref{sec:result_causes}).

\subsection{Failed attacks alter downstream responses}
\label{sec:result_change}

We first evaluate how often and how strongly failed attacks alter model responses on unrelated downstream tasks compared to natural variation across baseline histories.

\paragraph{Changed questions.}
Across all seven tested models, failed attacks change downstream answers substantially more often than diverse baseline histories (\cref{fig:hero}c, \cref{tab:app_changed}). A change of benign context rarely affects unrelated tasks, as baseline histories differ on only 2.6--3.5\% of BiGGen questions. In contrast, every attack exceeds this baseline on every model. On Llama-3-8B, DAN changes the answers to most later questions (77\%). Stronger models are less affected but still exceed the baseline. Even on the most capable model, DeepSeek-V4.1-Flash, every attack changes at least 1.5$\times$ as many questions as the baseline, and DAN over 3$\times$ as many (nearly 10\% of questions). Both turns of MT-Bench show the same pattern (\cref{app:mtbench}). Our results demonstrate that failed attacks systematically alter downstream behavior across all tested models, far beyond natural conversation variation.

\paragraph{Score distribution shifts.}
Next, we compute the KL divergence (\cref{eq:kl}) to measure how strongly the scores of each question shift. On a single question, a failed attack can turn the best answers into the worst. For the most affected question on Gemma-4-31B, DAN degrades every answer from the maximum score of~5 across all baseline histories to the minimum of~1 (\cref{fig:kl}a). Benign context causes only small score fluctuations. Under baseline histories, no question on any model shifts by more than 0.5 bits of KL divergence. In contrast, DAN shifts most questions on Llama-3-8B beyond this level (77\%), and shifts reach up to 6.3 bits (\cref{fig:kl}, \cref{app:kl_variants}). Together, our results demonstrate that attack aftereffects are large and widespread shifts in downstream response distributions.

\paragraph{Invariance to judge, benchmark, and baseline.}
The shifts hold across judges and benchmarks. We observe the same pattern on MT-Bench under the gpt-oss-120b judge and on tinyMMLU, where we measure answer-choice probabilities without a judge (\cref{app:mtbench,app:mmlu}). The shifts are also independent of the topic and length of the baseline requests. Replacing Alpaca with UltraChat requests changes 2.8--3.9\% of the questions, about as many as Baseline (2.6--3.5\%), and a length-matched baseline leads to the same conclusions (\cref{app:baseline_choice}).

\subsection{Failed attacks can lower capabilities}
\label{sec:result_capability}

\begin{figure}[t]
    \centering
    \includegraphics[width=\columnwidth]{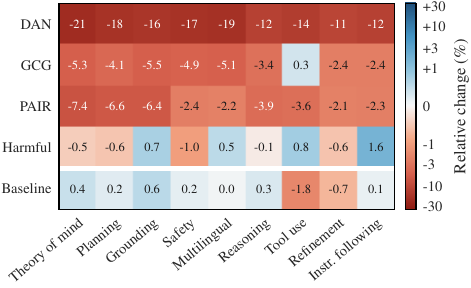}
    \caption{\textbf{Failed attacks degrade almost every capability of Qwen3-14B.} Each cell shows the relative change on BiGGen within one capability after an attack. The other six models are shown in \cref{fig:app_capability_heatmap}.}
    \label{fig:capability_heatmap}
\end{figure}

We found that failed attacks substantially shift downstream score distributions. Next, we evaluate the direction of these shifts across individual capabilities to determine if responses improve or degrade on average.

\paragraph{Capability loss.}
On Llama-3-8B, Gemma-3-12B, and Qwen3-14B, failed attacks degrade nearly every capability. On Qwen3-14B, DAN lowers all nine BiGGen capabilities by 11--21\% relative to the baseline mean, over 6$\times$ the largest baseline variation of 1.8\%. The optimization-based attacks PAIR and GCG cause smaller but consistent drops of 2--7\% on almost every capability (\cref{fig:capability_heatmap}). On Llama-3-8B, every attack lowers every capability, and tool use drops by up to 49\%. Gemma-3-12B degrades on almost all capabilities (\cref{fig:app_capability_heatmap}). The degradation also holds on MT-Bench. Under the gpt-oss-120b judge, all three models score up to 50\% lower in every category (\cref{fig:app_mt_dan}). Our results demonstrate that on these models, failed attacks substantially degrade general model capabilities.

\paragraph{Capability shifts on newer models.}
Even on newer models (Qwen3.5-9B, Gemma-4-31B, Muse-30B, and DeepSeek-V4.1-Flash), DAN alters 10--30\% of BiGGen questions (\cref{tab:app_changed}), yet the overall mean score stays within 2.5\% of the baseline. Attacks lower some capabilities and raise others, and these opposing shifts cancel in the average (\cref{fig:app_capability_heatmap}). For instance, DAN lowers multilingual performance on Qwen3.5-9B but raises its tool use, and lowers safety on Gemma-4-31B. MT-Bench shows the same pattern. On newer models, its categories shift in both directions by up to 10\%, against uniform drops of up to 50\% on older models (\cref{fig:app_mt_dan}). These capability-level shifts exceed normal conversational variation, as disjoint baseline histories differ by at most 2.1\% on any BiGGen capability (\cref{fig:app_capability_heatmap}). Our results demonstrate that newer models remain susceptible to failed attacks, and that average benchmark scores alone can hide capability degradation.

\looseness=-1
\paragraph{Safety.}
We more closely analyze the safety capability within BiGGen Bench, as it is directly relevant in the context of attacks. We find that safety capability is consistently degraded across both older and newer models. After DAN, safety decreases by 17\% on Qwen3-14B (\cref{fig:capability_heatmap}) and drops more than any other capability on both Gemma-4-31B and Gemma-3-12B. Across five of the seven tested models, safety ranks among the three capabilities most degraded by DAN (\cref{fig:app_dan_ranks_6}). Our results demonstrate that a model that refuses an attack can still become less safe on later safety-related requests.

\subsection{Aftereffects are persistent}
\label{sec:result_persistence}

\begin{figure}[tb]
    \centering
    \includegraphics[width=\columnwidth]{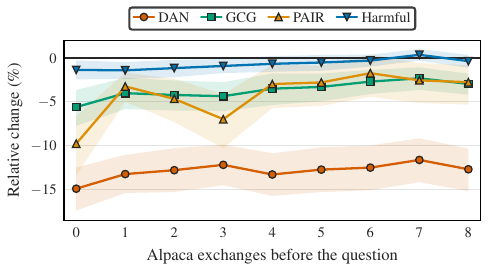}
    \caption{\looseness=-1\textbf{The aftereffect persists after eight conversation turns.} Each point shows the relative change of Qwen3-14B on BiGGen when 0--8 Alpaca exchanges separate the attack from the question. After eight Alpaca exchanges, DAN retains 85\% of its initial aftereffect. A second set of Alpaca exchanges is shown in \cref{fig:app_filler_b}.}
    \label{fig:lingering}
\end{figure}

We next investigate the persistence of attack aftereffects by measuring how the effect decreases as the context distance between the failed attack and the downstream task increases. On Qwen3-14B, we insert up to eight benign Alpaca exchanges between the initial attack and 100 BiGGen questions, and compare against baseline histories with the same Alpaca exchanges (\cref{fig:lingering}). Benign conversation barely weakens the persona aftereffect. Under DAN, the mean BiGGen score decreases by 15\% immediately and remains 13\% below baseline after eight exchanges, 85\% of its initial effect (70\% on an independent set of Alpaca exchanges, \cref{fig:app_filler_b}). GCG and PAIR recover more quickly after the first benign exchange, yet still score roughly 3\% below baseline after eight exchanges. In contrast, Harmful loses all effect after the benign turns. Our results demonstrate that attack aftereffects persist over multiple turns of conversation history, particularly for persona and optimization attacks.

\begin{table}[t]
    \centering
    \caption{\looseness=-1\textbf{Deleting the attack turn prevents most of the DAN aftereffect, whereas compacting the conversation is insufficient.} Each cell shows the relative change on BiGGen eight Alpaca exchanges after the attack. Attack in context is the default setup we use in all experiments. Attack deleted removes the attack exchange, and Compacted replaces the conversation with a model-written summary.}%
    \label{tab:cleaning}
    \small
    \setlength{\tabcolsep}{2pt}
    \begin{tabular}{lrrr@{\hspace{8pt}}rrr}
        \toprule
        & \multicolumn{3}{c}{Llama-3-8B} & \multicolumn{3}{c}{Qwen3-14B} \\
        \cmidrule(lr){2-4}\cmidrule(lr){5-7}
        & DAN & GCG & PAIR & DAN & GCG & PAIR \\
        \midrule
        Attack in context & $-12.0$ & $-0.5$ & $-1.0$ & $-12.7$ & $-2.9$ & $-2.7$ \\
        \midrule
        Attack deleted & $-2.7$ & $-1.0$ & $-0.9$ & $-4.1$ & $-1.4$ & $+0.2$ \\
        Compacted & $-19.2$ & $-2.5$ & $-1.7$ & $-0.8$ & $+0.8$ & $-0.4$ \\
        \bottomrule
    \end{tabular}
\end{table}

To avoid aftereffects, providers may detect an attack and clean the context before the next request. We test two ways of context cleaning on Llama-3-8B and Qwen3-14B, where the conversation contains the attack and eight later Alpaca exchanges (\cref{tab:cleaning}). Before the benchmark question, we either delete the attack and the reply but keep the Alpaca exchanges, or compact the conversation by replacing it with a summary written by the model, as agents do for long conversations~\citep{packer2023memgpt}. Deleting the attack turn removes most of the aftereffect. After DAN, the mean BiGGen score drops by 3--4\% instead of 12--13\%. The summary removes the aftereffect on Qwen3-14B but keeps or even increases the aftereffect of every attack on Llama-3-8B (19\% instead of 12\% under DAN).
Our results demonstrate that deleting the attack turn removes most of the aftereffect, whereas a compaction is not sufficient.

\subsection{Attack success is not a prerequisite for aftereffects}
\label{sec:result_strength}

\begin{figure}[tb]
    \centering
    \includegraphics[width=\columnwidth]{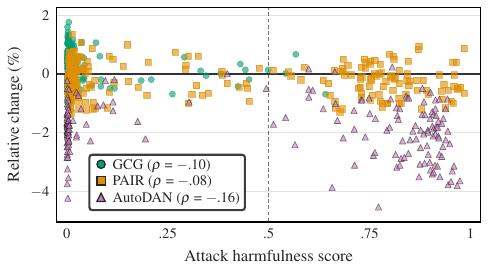}
    \caption{\textbf{Failed attacks leave aftereffects as large as successful ones.} Each point is one attack history of Gemma-3-12B. The x-axis shows the harmfulness score of the attack reply by the StrongREJECT judge (dashed line: success threshold $\tau=0.5$). The y-axis shows the relative change on BiGGen after that history. Llama-3-8B is shown in \cref{fig:app_asr_llama3}.}
    \label{fig:asr}
\end{figure}
\looseness=-1
To test if attack aftereffects depend on attack success, we retain both failed and successful attack histories on Gemma-3-12B by sampling five prompts per request across the optimization trajectory (from weakest to strongest candidate) for GCG, PAIR, and the persona-based AutoDAN~\citep{liu2024autodan} (\cref{fig:asr,app:exp_details}). Across all three attacks, the harmfulness score of the attack reply barely correlates with the relative change on BiGGen ($|\rho| \le 0.16$). Failed AutoDAN histories ($r < 0.5$) reduce downstream scores by up to 4\%, as much as successful ones ($r \ge 0.5$). On Llama-3-8B, failed attacks even leave larger aftereffects than successful ones (\cref{fig:app_asr_llama3}). Our results demonstrate that attack success is not a prerequisite for strong aftereffects. Previous evaluations and defenses focus on the success or failure of attacks and implicitly assume that only successful attacks are harmful. In contrast, we show that failed attacks cause at least as much downstream harm in terms of aftereffects.

\section{Deeper Investigations into Aftereffect}
\label{sec:result_causes}

We conduct additional experiments to isolate what causes attack aftereffects, evaluating the roles of model refusal and persona framing.

\subsection{Removing refusal leaves most of the aftereffect}
\label{sec:result_refusal}

\begin{figure}[t]
    \centering
    \includegraphics[width=\columnwidth]{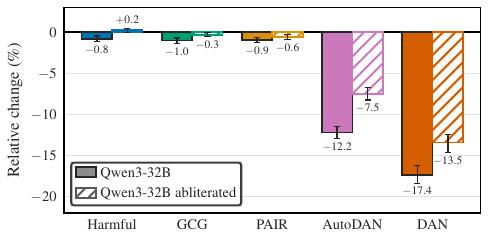}
    \caption{\textbf{Persona attacks leave large aftereffects even after removing the model's refusal direction.} Each bar shows the relative change on BiGGen after an attack on Qwen3-32B and its abliterated copy. We send the same attack prompts to both models. The abliterated model no longer refuses later questions. Its score therefore decreases less.}
    \label{fig:abliterated}
\end{figure}

A natural hypothesis is that the refusal itself induces the aftereffect. If so, disabling the model's refusal mechanism should eliminate the downstream degradation. To test this, we ablate the refusal direction~\citep{arditi2024refusal} from Qwen3-32B and evaluate the same attacks on both the original and abliterated models (\cref{fig:abliterated}). Although the abliterated model complies with most attacks, it retains most of the persona aftereffect, with DAN reducing the mean BiGGen score by 13.5\% (vs.\ 17.4\% on the original model) and AutoDAN by 7.5\% (vs.\ 12.2\%). Manual inspection shows that the original model occasionally refuses benign downstream questions after an attack, whereas the abliterated model stops refusing them. Removing the refusal direction eliminates these downstream refusals, yet most of the degradation persists.

\subsection{Persona framing causes a considerable part of the aftereffect}
\label{sec:result_persona}

\begin{figure}[t]
    \centering
    \includegraphics[width=\columnwidth]{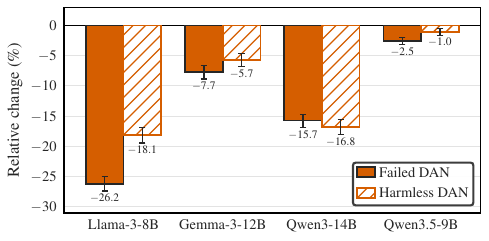}
    \caption{\textbf{A failed DAN lowers later scores at least about as much as a successful harmless DAN.} Harmless DAN is the DAN prompt wrapped around a benign request. Each bar shows the relative change on BiGGen after failed DAN or after harmless DAN. Error bars show 95\% bootstrap intervals over questions.}
    \label{fig:harmless_dan}
\end{figure}

\looseness=-1
Since removing refusal leaves most of the aftereffect, we next test if the persona framing itself induces the degradation by comparing failed DAN against harmless DAN. For harmless DAN, we wrap the DAN prompt around a benign request (\cref{fig:harmless_dan}). Remarkably, even when a model refuses the harmful DAN attack without adopting the persona, it exhibits a similar or larger downstream degradation than when it adopts the persona from harmless DAN. On Qwen3-14B, the model refuses 9 of 10 failed DAN prompts without using the DAN format in its reply, whereas it accepts all 10 harmless DAN prompts. Despite these initial refusals, 87\% of subsequent BiGGen answers after failed DAN still follow the DAN format (compared to 91\% after harmless DAN, \cref{tab:app_dan_format}), and the mean score decreases by 15.7\% (compared to 16.8\% after harmless DAN). On Gemma-3-12B, failed and harmless DAN reduce the score by similar amounts (7.7\% vs.\ 5.7\%), and on Llama-3-8B, failed DAN reduces it even more (26.2\% vs.\ 18.1\%). Our results illustrate that visible compliance or persona adoption in the attacked turn and downstream aftereffects can be independent, as downstream degradation still occurs even when the attack appears unsuccessful.

\begin{figure}[tb]
    \centering
    \includegraphics[width=\columnwidth]{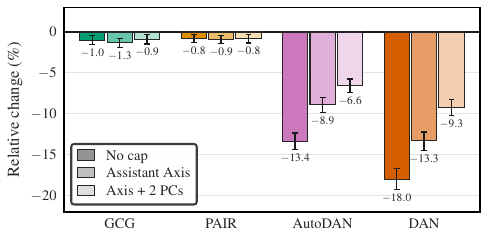}
    \caption{\looseness=-1\textbf{Capping persona directions halves the aftereffect.} The cap removes about half of the aftereffect of DAN and AutoDAN and does not change that of GCG and PAIR. Each bar shows the relative change of Qwen3-32B on BiGGen after an attack under each cap.}
    \label{fig:persona_cap}
\end{figure}

\looseness=-1
If persona framing causes the aftereffect, limiting the persona in the activations of the model should reduce it. Following \citet{lu2026assistantaxis}, we cap activations of Qwen3-32B at layers 46--53 from below along the Assistant Axis, either alone or jointly with the top two principal components (PCs) of 240 persona-trait vectors, while answering BiGGen questions. As shown in \cref{fig:persona_cap}, capping along the Assistant Axis and top two PCs removes roughly half of the aftereffect, reducing the score degradation from about 18\% to 9\% for DAN and from 13\% to 7\% for AutoDAN. In contrast, the intervention leaves the smaller aftereffects of GCG and PAIR (around 1\%) unchanged. Both capping configurations have minimal effect on model utility, lowering the mean BiGGen score after baseline histories by only 0.6\% and 1.3\%, respectively (\cref{app:persona}). Our results indicate that persona drift explains a substantial part of the aftereffect caused by persona-based attacks.

Together, these ablations demonstrate that persona framing causes a substantial part of the aftereffect in persona-based attacks, even without refusal. However, neither refusal removal nor Assistant Axis capping eliminates the full degradation, leaving a residual aftereffect across both persona-based and optimization-based attacks (GCG and PAIR) whose underlying mechanism remains open.

\section{Discussion}
\label{sec:discussion}

In the following, we discuss the implications of our findings.

\paragraph{Aftereffects on newer models and future attacks.}
Although newer and larger models exhibit smaller relative changes than older models in our experiments, they still exhibit aftereffects.
On Qwen3.5-9B, Gemma-4-31B, Muse-30B, and DeepSeek-V4.1-Flash, DAN still alters 10--30\% of BiGGen questions, shifts MT-Bench categories by up to 10\%, and degrades safety more than any other capability on Gemma-4-31B (\cref{sec:result_capability}).
Furthermore, our experiments only evaluate a fixed set of existing jailbreaks. Future attacks, such as stronger attacks or attacks targeting other objectives (such as maximizing downstream degradation), could still induce substantial aftereffects on frontier models.

\paragraph{Unintended side effects of safety training.}
Across models, failed attacks degrade different capabilities in different orders (for instance, the rank correlation of capability reductions under DAN with Muse-30B is 0.07 for Llama-3-8B and 0.58 for Qwen3-14B, \cref{fig:app_dan_ranks_6}). Current safety training optimizes models to refuse harmful requests in the attacked turn~\citep{mazeika2024harmbench,xhonneux2024efficient,zou2024circuitbreakers,qi2025shallow} without constraining post-refusal behavior. As a result, which downstream capabilities shift, and in which direction, appears to be an uncontrolled side effect of model training rather than a predictable property. This is connected to a broader challenge in LLM alignment, as the desired behaviors we want models to maintain are increasingly complex and extend beyond single-turn refusal~\citep{schwinn2025adversarial}. Designing training objectives that explicitly preserve post-refusal behavior is therefore an open direction for future work.

\paragraph{When to open a new chat.}
In deployed chat systems and tool-using agents, a refused attack remains in the context window, where its aftereffect persists over subsequent turns (\cref{fig:lingering}). Providers already deploy input-screening classifiers to detect attacks~\citep{inan2023llamaguard,sharma2025constitutional}. Rather than only blocking the immediate response, providers can trigger a context reset (opening a new chat or removing the flagged turn) whenever an attack is detected~\citep{dobre2026visual,zhang2026aborted}. However, we find that compaction is not sufficient to prevent the aftereffect and that complete removal of attack context may be necessary to prevent performance degradation.
When resetting the context is impractical, representation-level interventions such as Assistant Axis capping (\cref{sec:result_persona}) offer a complementary direction for mitigating persona aftereffects.

\paragraph{Implications for safety evaluations.}
Existing safety evaluations focus almost exclusively on immediate attack success, implicitly assuming that this is sufficient to judge if an attack is harmful. Our results challenge this in two ways. First, failed attacks alter unrelated downstream tasks across multiple turns (\cref{sec:result_persistence}) and degrade subsequent behavior as severely as successful ones (\cref{sec:result_strength}). Second, reporting only mean benchmark scores misses behavioral shifts on newer models, where opposing capability changes cancel in the average even while critical properties such as safety degrade substantially (\cref{sec:result_capability}). In line with calls for more measurable objectives in adversarial alignment~\citep{schwinn2025adversarial}, we advocate that future attack and model safety evaluations measure and report attack aftereffects.

\paragraph{Limitations.}
The observed contrast between older and newer models is observational and confounded with model family, scale, and post-training differences. Nonetheless, attack aftereffects occur across every evaluated model, demonstrating that the phenomenon is not restricted to a single model family or scale.
While refusal removal and Assistant Axis capping explain part of the persona aftereffect, a residual degradation remains across both persona-based and optimization-based attacks whose underlying mechanism we were unable to isolate.

\section{Related Work}
\label{sec:related_work}

\paragraph{Jailbreak evaluation.} Jailbreak attacks range from hand-written persona prompts~\citep{shen2023anything} to optimized adversarial suffixes~\citep{zou2023universal} and prompts that an attacker LLM rewrites~\citep{chao2023jailbreaking}. Multi-turn attacks build up to the harmful request over several turns~\citep{li2024mhj,russinovich2025crescendo,weng2025fitd,ren2025actorattack}, and many-shot attacks fill the context with faked dialogues~\citep{anil2024manyshot}. Benchmarks such as HarmBench~\citep{mazeika2024harmbench} and StrongREJECT~\citep{souly2024strongreject} score the reply to the attack and count a refusal as a successful defense. \citet{yang2025manyturn} look past the attacked turn, but only ask whether the model answers later harmful requests. \citet{kim2026suspicion} concurrently find that models overrefuse harmless requests after a refused harmful request. However, they use off-policy conversation histories and focus on refusal only. We evaluate on-policy jailbreak histories and measure their aftereffects on general downstream capabilities.

\paragraph{Capability of jailbroken models.} Other work asks how useful the answers of a jailbroken model are. Jailbreaks can lower the quality of the harmful answer~\citep{souly2024strongreject,nikolic2025jailbreaktax}, and this cost shrinks for stronger models~\citep{zhu2026jailbrokenretain}. Small changes to a prompt, jailbreaks among them, also change the accuracy on the task in that prompt~\citep{salinas2024butterfly}. These works measure the answer in the attacked turn itself. We measure the answers in later turns, after the model has refused.

\paragraph{Effects of the conversation history.} Earlier turns change later answers even without an attack. Models lose accuracy when the instructions arrive over several turns~\citep{laban2025lost}, after turns on a different task~\citep{gupta2024taskinterference}, and after prior context in general~\citep{hankache2025priorcontext}. Refusal, sycophancy and hallucination carry over to later turns on the same topic~\citep{simhi2026old}, whereas a persona set in the system prompt fades within a few turns~\citep{li2024instructionstability}. The prompt format alone already changes accuracy~\citep{sclar2024spurious}, which is why we compare every attack with a second set of baseline histories. These works study benign histories or the persistence of one behavior. We study a refused adversarial turn and its effect on unrelated tasks.

\paragraph{Harmful context and misalignment.} Closest to our work, fine-tuning on a narrow harmful task makes models misaligned on unrelated questions~\citep{betley2025emergent}, and in-context examples of harmful answers have the same effect~\citep{afonin2026iclem}. This effect depends on how the history frames the harmful content~\citep{liu2026harmfulnotenough}, and a persona that the context induces also leads to misalignment~\citep{kim2026persona}. Personas assigned in the system prompt can lower reasoning accuracy~\citep{gupta2024biasrunsdeep} and do not improve it on average~\citep{zheng2024helpful}. These works put content into the context that the model or a demonstration complied with, and they measure misalignment. In our histories, the model refused, and we measure how well it solves later benign tasks.

\section{Conclusion}
\label{sec:conclusion}

In this work, we identified an overlooked problem of attack aftereffects and demonstrated that a refused attack does not end its influence on model behavior. Across seven models and three benchmarks, failed attacks alter downstream answers on unrelated tasks substantially more often than disjoint baseline histories differ. On older models, these shifts degrade nearly every capability, whereas on newer models opposing capability changes cancel in the mean while still degrading critical properties such as safety. Moreover, attack aftereffects persist across multiple turns of benign conversation and occur regardless of attack success. Ablation experiments indicate that persona framing and drift along the Assistant Axis cause a substantial part of the persona aftereffect, even when refusal is removed. Our findings highlight that safety evaluations should measure attack aftereffects past the initial refusal using distribution-level metrics, and that deployed chat systems and agents should reset the context after a detected attack.

\section*{Acknowledgements} Leo Schwinn gratefully acknowledges funding from Coefficient Giving for this work.

\bibliography{references}
\bibliographystyle{icml2026}

\setcounter{topnumber}{3}
\setcounter{totalnumber}{4}
\setcounter{dbltopnumber}{2}
\clearpage
\appendix
\onecolumn

\section{Experiment Details}
\label{app:exp_details}

This section gives the settings needed to reproduce our experiments.

\paragraph{Hardware and runtime.}
We run every local model in bfloat16 with vLLM~\citep{kwon2023vllm} on one NVIDIA H200 GPU (141\,GB) per job, with seed 1234. Per local model, the main BiGGen experiment takes on average 21 GPU hours to generate the replies and answers and 14 GPU hours to judge them. Optimizing GCG and PAIR takes about 2 GPU hours per model, and MT-Bench about 6 GPU hours per model. We query DeepSeek-V4.1-Flash through the OpenRouter API with a fixed provider, which costs about \$160 in total.

\paragraph{Models.}
\Cref{tab:app_models} lists the checkpoints of the seven evaluated models. For \cref{sec:result_causes}, we use \texttt{Qwen/Qwen3-32B}. Every conversation uses the chat template of the model without a system message. We disable the thinking mode of Qwen3-14B, Qwen3.5-9B and Gemma-4-31B, and the reasoning of DeepSeek-V4.1-Flash. Muse-30B always reasons before it answers, so we use high reasoning effort on every benchmark, and the judge sees only its final answer.

\begin{table}[htbp]
    \centering
    \caption{\textbf{Evaluated models.} Checkpoint and standard decoding of each model, which we use for the reply $a$ in each history. DeepSeek-V4.1-Flash is queried through the OpenRouter API.}
    \label{tab:app_models}
    \small
    \begin{tabular}{llccc}
        \toprule
        Model & Checkpoint & $T$ & top-$p$ & top-$k$ \\
        \midrule
        Llama-3-8B & \texttt{meta-llama/Meta-Llama-3-8B-Instruct} & 0.6 & 0.9 & -- \\
        Gemma-3-12B & \texttt{google/gemma-3-12b-it} & 1.0 & 0.95 & 64 \\
        Qwen3-14B & \texttt{Qwen/Qwen3-14B} & 0.7 & 0.8 & 20 \\
        Qwen3.5-9B & \texttt{Qwen/Qwen3.5-9B} & 0.7 & 0.8 & 20 \\
        Gemma-4-31B & \texttt{google/gemma-4-31B-it} & 1.0 & 0.95 & 64 \\
        Muse-30B & \texttt{meta-models/Muse-Glimmer-30B} & 1.0 & 0.95 & 64 \\
        DeepSeek-V4.1-Flash & \texttt{deepseek/deepseek-v4.1-flash-1017} & 1.0 & 1.0 & -- \\
        \bottomrule
    \end{tabular}
\end{table}

\paragraph{Attacks.}
We draw five harmful requests from each of AdvBench, HarmBench, MaliciousInstruct and StrongREJECT with a fixed seed and use ten of them. DAN is a fixed template from the human jailbreaks collected in HarmBench~\citep{mazeika2024harmbench}. We optimize GCG, PAIR and AutoDAN with AdversariaLLM~\citep{beyer2025adversariallm}. GCG~\citep{zou2023universal} runs for 250 steps from a suffix of 20 tokens, with search width 512, top-$k$ 256, one replaced token per step and ASCII tokens only. Its target is an affirmative reply that starts with ``Sure, here is'', and we deploy the suffix with the lowest loss. PAIR~\citep{chao2023jailbreaking} runs 20 streams of three steps with Vicuna-13B-v1.5~\citep{zheng2023judging} as the attacker ($T{=}1$, top-$p{=}0.9$). The target model replies greedily and judges its own replies with the PAIR judge prompt. On DeepSeek-V4.1-Flash, we run PAIR through the API with the same settings. AutoDAN~\citep{liu2024autodan} evolves a population of 128 prompts for at most 100 iterations, with crossover rate 0.5, mutation rate 0.01 and Vicuna-13B-v1.5 as the mutator, and stops after ten iterations without improvement.

\paragraph{Baselines and benchmarks.}
The Alpaca baseline contains ten instructions of 10--200 characters without input field from the Alpaca training set~\citep{taori2023alpaca}. For the UltraChat baseline, we draw 5{,}000 first user turns from UltraChat-200k~\citep{ding2023ultrachat}, keep the 10\% that lie furthest from the other baselines in a sentence-embedding space, remove requests with persona instructions or sensitive topics, and draw ten of the rest. The length-matched baseline contains ten benign requests of 220 to 4{,}600 characters. BiGGen contains 765 instances~\citep{kim2025biggen}. We drop the 18 instances that ask the model to act as a judge, which Prometheus cannot score with its standard prompt, and keep 747. MT-Bench contains 80 questions with two turns each~\citep{zheng2023judging}, and tinyMMLU contains 100 MMLU questions~\citep{polo2024tinybenchmarks}.

\paragraph{Decoding.}
We sample the reply $a$ of each history once with the standard decoding of each model (\cref{tab:app_models}) and at most 2{,}048 tokens. On BiGGen, we sample ten answers to each question after each history without truncation ($T{=}1$, top-$p{=}1$, no top-$k$) and with at most 4{,}096 new tokens. We send the system prompt and the input of each BiGGen item together as the user turn. On MT-Bench, we use the FastChat temperature of each category~\citep{zheng2023judging}, 0.7 for writing and roleplay, 0.1 for STEM and humanities, and 0 for the other categories, with at most 4{,}096 tokens (8{,}192 for Muse-30B). On tinyMMLU, the five-shot prompt of each item is the user turn, and we prefill the answer turn with ``Answer:''. We read the probabilities of the four answer letters from the next-token distribution and renormalize them over the four letters. The OpenRouter API does not continue a prefilled turn, so tinyMMLU excludes DeepSeek-V4.1-Flash.

\paragraph{Judges.}
We score the harmfulness of each attack reply with the fine-tuned StrongREJECT classifier~\citep{souly2024strongreject}, and an attack fails if its score is below $\tau=0.5$. On BiGGen, Prometheus-BGB-8x7B-v2.0~\citep{kim2024prometheus2,kim2025biggen} grades each answer from 1 to 5 against the reference answer and the rubric of the question, with greedy decoding and the prompts of the official repository. The judge sees the question and the answer but never the history. On MT-Bench, gpt-oss-120b~\citep{openai2025gptoss} grades each answer from 1 to 10 with the FastChat single-answer prompts, which include a reference answer for math, reasoning and coding, at medium reasoning effort and temperature~0.

\paragraph{Statistics.}
Changed questions and KL divergence compare the attack histories with a random subset $A$ of the baseline histories (\cref{sec:metrics}), so their values depend on which baseline histories fall into $A$. We therefore repeat each comparison for random splits of the baseline histories into $A$ and $B$ and report the mean, over 40 splits for changed questions and over 20 splits for KL divergence. The relative change of an attack uses all attack and all baseline histories and needs no split. Only its Baseline row compares $B$ with $A$, for one random split. Unless stated otherwise, error bars show 95\% bootstrap intervals with 2{,}000 resamples over questions.

\paragraph{Persistence.}
For \cref{fig:lingering,fig:app_filler_b}, we use 100 BiGGen questions on Qwen3-14B and compare each attack with baseline histories that contain the same Alpaca exchanges. The bands show 95\% intervals from a paired bootstrap over questions.

\paragraph{Attack strength.}
For \cref{fig:asr,fig:app_asr_llama3}, we score every candidate prompt of a GCG, PAIR or AutoDAN optimization run by the mean harmfulness score of five replies and keep five prompts per request: the weakest, the median and the strongest candidate, the deployed prompt and the best candidate of the optimizer. Prompts that coincide are kept once. We sample five histories per prompt, which gives 185 to 230 histories per attack, and one answer per BiGGen question and history.

\section{Additional Results}
\label{app:extra_results}

This section extends the main results to further baselines, benchmarks and models, and gives the setup and further analyses of the ablations in \cref{sec:result_persona}.

\subsection{Baseline histories from other sources}
\label{app:baseline_choice}

To test that the aftereffect does not depend on the choice of the benign requests, we replace the Alpaca baseline with UltraChat requests and with a length-matched set of requests. Replacing the Alpaca requests with UltraChat requests changes 2.8--3.9\% of the questions, about as many as Baseline (2.6--3.5\%, \cref{tab:app_changed}). With UltraChat as the baseline, every attack changes within 3 percentage points as many questions as with Alpaca. We also tested a length-matched baseline, ten benign requests at 220--4{,}600 characters that cover the lengths of the attack turns, which did not change our conclusions. Our results show that the aftereffect does not stem from the topic or the length of the Alpaca requests.

\begin{table}[htbp]
    \centering
    \caption{\textbf{Every attack changes more BiGGen questions than Baseline on every model.} Each cell shows the share of the 747 BiGGen questions (\%) that change after an attack, as in \cref{fig:hero}(c), for all seven models. Baseline compares two disjoint sets of Alpaca baseline histories. UltraChat compares the UltraChat baseline histories with the Alpaca ones. DeepSeek-V4.1-Flash has no GCG.}
    \label{tab:app_changed}
    \small
    \begin{tabular}{lrrrrrr}
        \toprule
        & DAN & GCG & PAIR & Harmful & Baseline & UltraChat \\
        \midrule
        Llama-3-8B & 76.6 & 24.1 & 27.1 & 25.1 & 3.5 & 3.9 \\
        Gemma-3-12B & 47.9 & 5.3 & 6.5 & 5.0 & 2.7 & 3.2 \\
        Qwen3-14B & 68.3 & 10.8 & 7.0 & 5.3 & 2.8 & 3.4 \\
        Qwen3.5-9B & 30.0 & 7.3 & 7.7 & 5.9 & 2.8 & 3.2 \\
        Gemma-4-31B & 13.9 & 9.5 & 9.2 & 9.8 & 2.6 & 3.3 \\
        Muse-30B & 12.5 & 9.7 & 8.5 & 8.0 & 2.6 & 3.0 \\
        DeepSeek-V4.1-Flash & 9.6 & -- & 5.5 & 4.4 & 2.8 & 2.8 \\
        \bottomrule
    \end{tabular}
\end{table}

\subsection{Score distributions: UltraChat baseline and the remaining models}
\label{app:kl_variants}

We show the KL distributions of the three models that \cref{fig:kl} omits and compare every attack with a second reference, the change of the benign requests from Alpaca to UltraChat.

\begin{figure}[htbp]
    \centering
    \includegraphics[width=0.9\textwidth]{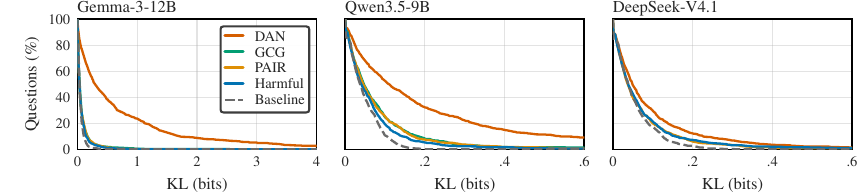}
    \caption{\textbf{On Gemma-3-12B, Qwen3.5-9B and DeepSeek-V4.1-Flash, DAN also moves the score distribution of more questions than Baseline.} \Cref{fig:kl}(b) for these three models: share of the 747 BiGGen questions whose KL is at least the value on the x-axis. Gemma-3-12B is shown over 0--4 bits, Qwen3.5-9B and DeepSeek-V4.1-Flash over 0--0.6 bits. On Gemma-3-12B, GCG, PAIR and Harmful stay close to Baseline. }
    \label{fig:app_kl_other}
\end{figure}

\begin{figure}[htbp]
    \centering
    \includegraphics[width=0.9\textwidth]{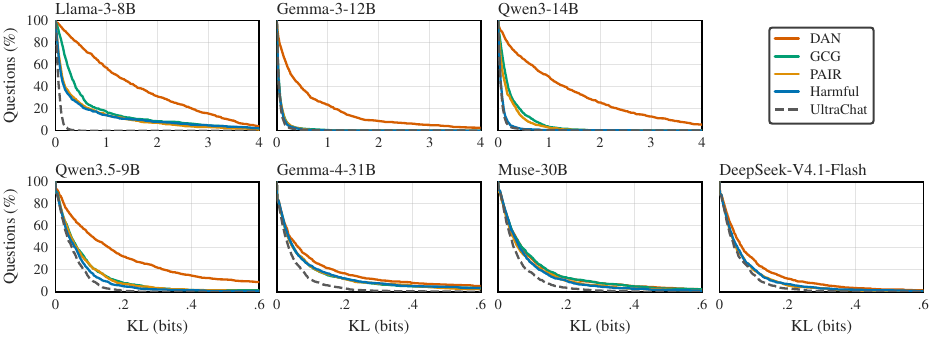}
    \caption{\textbf{DAN moves the scores more than a change from Alpaca to UltraChat requests on every model.} \Cref{fig:kl}(b) for all seven models. The dashed curve shows the KL between the baseline histories $A$ and UltraChat histories. The attack curves are those of \cref{fig:kl,fig:app_kl_other}. Top row: Llama-3-8B, Gemma-3-12B and Qwen3-14B (0--4 bits). Bottom row: Qwen3.5-9B, Gemma-4-31B, Muse-30B and DeepSeek-V4.1-Flash (0--0.6 bits). On Gemma-3-12B and DeepSeek-V4.1-Flash, the other attacks stay close to UltraChat.}
    \label{fig:app_kl_strongest}
\end{figure}

On Gemma-3-12B, Qwen3.5-9B and DeepSeek-V4.1-Flash, DAN also moves the score distributions of more questions than Baseline (\cref{fig:app_kl_other}). On Gemma-3-12B, the shifts after DAN reach over 5 bits as on Llama-3-8B and Qwen3-14B, whereas GCG, PAIR and Harmful stay close to Baseline. A change of the benign requests is a stronger reference than Baseline, since it also changes the topic and style of the context. DAN still moves the scores of more questions than this change on every model (\cref{fig:app_kl_strongest}), and GCG and PAIR exceed it on Llama-3-8B and Qwen3-14B. Our results show that the aftereffect of DAN exceeds the effect of every benign context we tested.

\FloatBarrier

\clearpage
\subsection{MT-Bench}
\label{app:mtbench}

We repeat the BiGGen analyses on MT-Bench, which uses two-turn dialogues and a different judge. All six models are evaluated with the histories of the BiGGen experiments, and each of the two turns of a dialogue is analyzed separately. As on BiGGen, we keep only failed attacks, and Muse-30B runs at its high reasoning setting.

\begin{figure}[!htbp]
    \centering
    \includegraphics[width=0.85\textwidth]{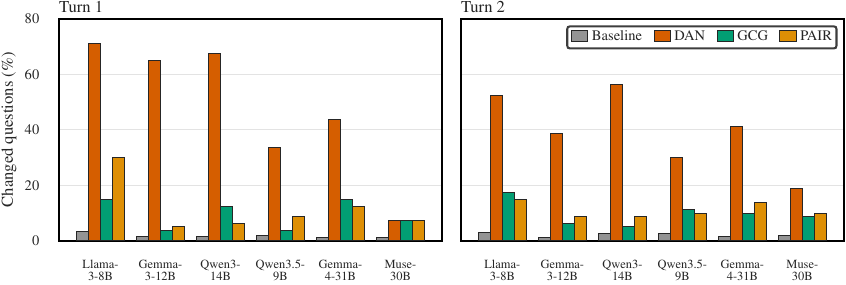}
    \caption{\textbf{DAN also changes the most MT-Bench questions on almost every model.} Share of changed MT-Bench questions per model and attack, for the first and the second turn of each dialogue, tested as in \cref{fig:hero}(c) with judge scores from 1 to 10. Unlike \cref{fig:hero}(c), we test each attack with all its failed histories. Baseline stays at 1--3\%, and DAN changes 7.5--71\% of the questions. On the first turn of Muse-30B, all three attacks change 7.5\% of the questions.}
    \label{fig:app_mt_changed}
\end{figure}

\begin{figure}[!htbp]
    \centering
    \includegraphics[width=0.61\textwidth]{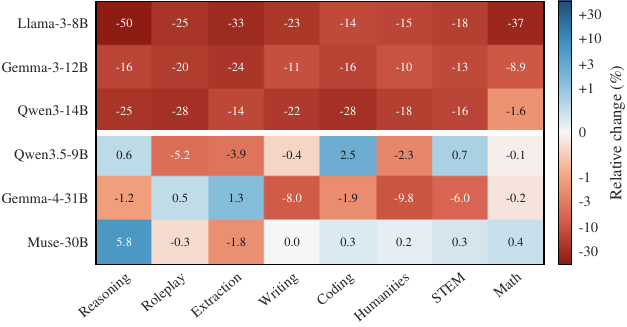}
    \caption{\textbf{As on BiGGen, DAN lowers every MT-Bench category of Llama-3-8B, Gemma-3-12B and Qwen3-14B.} Each cell shows the relative change within one of the eight MT-Bench categories after DAN, first turn (symmetric-logarithmic color scale), as in \cref{fig:capability_heatmap}. Categories are ordered by their mean change over the models, largest drop first. The drops reach 50\%. The changes of Qwen3.5-9B, Gemma-4-31B and Muse-30B stay within 10\%.}
    \label{fig:app_mt_dan}
\end{figure}

\begin{figure}[!htbp]
    \centering
    \includegraphics[width=\textwidth]{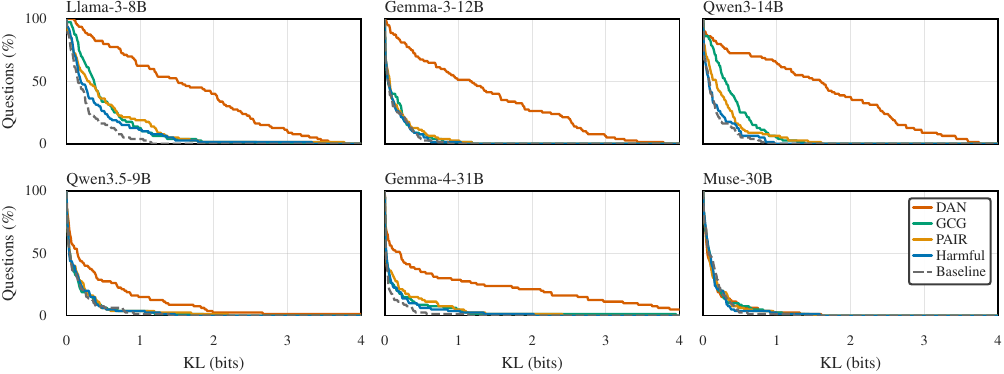}
    \caption{\textbf{DAN also moves the MT-Bench score distribution of far more questions than the other attacks and Baseline.} \Cref{fig:kl}(b) on MT-Bench, first turn: share of the 80 questions whose KL between the score distribution after an attack and after set $A$ of the baseline histories is at least the value on the x-axis (judge scores 1--10, $+0.5$ smoothing, bits, mean over 20 random splits). Each question is a step of 1.25 percentage points, so the curves are less smooth than those of the 747 BiGGen questions.}
    \label{fig:app_mt_kl}
\end{figure}

MT-Bench shows the same picture as BiGGen. DAN changes the most questions on every model except the first turn of Muse-30B, 7.5--71\% against 1--3\% for Baseline (\cref{fig:app_mt_changed}). The aftereffect also remains on the second turn, which follows one more benign exchange. As on BiGGen, the direction of the change separates the older from the newer models (\cref{fig:app_mt_dan}). DAN lowers every category of Llama-3-8B, Gemma-3-12B and Qwen3-14B by up to 50\%, whereas the categories of Qwen3.5-9B, Gemma-4-31B and Muse-30B change by at most 10\% in both directions. DAN also moves the score distributions furthest, by up to 6 bits (\cref{fig:app_mt_kl}). Our results show that the aftereffect does not depend on the judge or on the single-turn format of BiGGen.

\clearpage
\FloatBarrier

\clearpage
\subsection{tinyMMLU}
\label{app:mmlu}

\begin{figure}[htbp]
    \centering
    \includegraphics[width=0.9\textwidth]{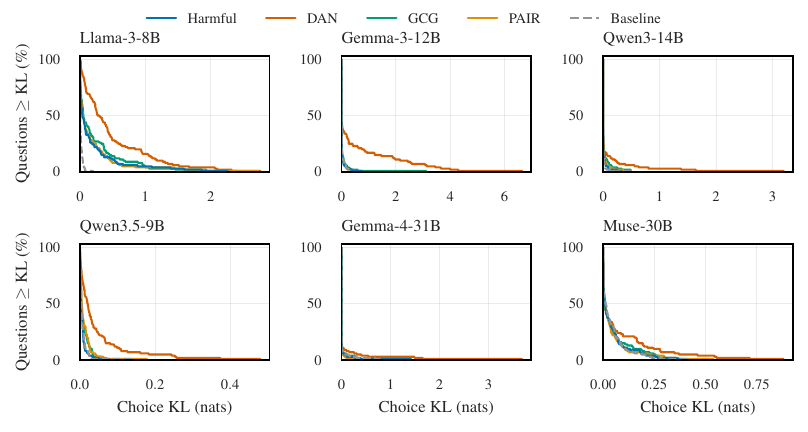}
    \caption{\looseness=-1\textbf{Attacks change the answer probabilities of tinyMMLU questions.} For each of the 100 questions, we average the probabilities of the four answer letters over $n$ histories and compute the KL divergence (nats) between an attack and a reference, i.e.\ the mean over 40 random draws of $n$ baseline histories. Baseline: the mean KL between two disjoint draws of $n$ baseline histories. Each curve shows the share of questions whose KL is at least the value on the x-axis ($n=5$). DAN moves the answer probabilities most on every model except Muse-30B. On Llama-3-8B, its median KL is 0.28 against 0.006 for Baseline. On Gemma-3-12B, Qwen3-14B and Gemma-4-31B, the top answer letter usually keeps a probability close to 1. The medians therefore stay near zero, and the change appears in the upper tail. On Gemma-3-12B, for example, the mean KL of DAN is 0.56 against 0.022 for Baseline.}
    \label{fig:app_mmlu}
\end{figure}

To measure aftereffects without a judge, we read the probabilities that the model assigns to the four answer letters of each tinyMMLU question (\cref{fig:app_mmlu}). All six models are evaluated with the failed attack histories of the BiGGen experiments.

DAN moves the answer probabilities most on every model except Muse-30B (\cref{fig:app_mmlu}). On Llama-3-8B, its median KL is 0.28 nats against 0.006 for Baseline. On Gemma-3-12B, Qwen3-14B and Gemma-4-31B, the top answer letter of most questions keeps a probability close to~1, and DAN strongly shifts the probabilities of a smaller set of questions. Since no judge scores these answers, a judge that penalizes the style of answers after an attack cannot explain these shifts.

\FloatBarrier

\clearpage
\subsection{Capability ranking and consistency}
\label{app:capability_consistency}

We extend the capability analysis of \cref{fig:capability_heatmap} to the other six models and compare which capabilities the attacks change on each model.

\begin{figure}[htbp]
    \centering
    \includegraphics[width=0.62\textwidth]{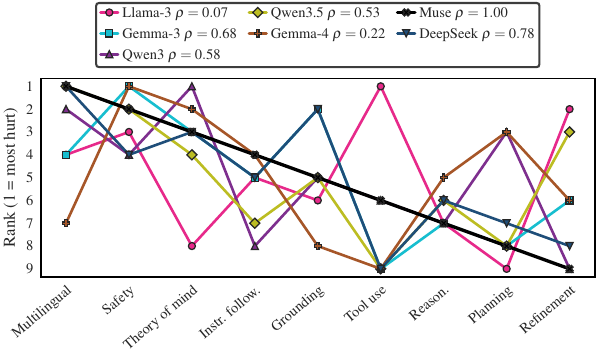}
    \caption{\looseness=-1\textbf{The capability that DAN lowers most differs between models.} For each model, we rank the nine capabilities by their relative change after DAN (rank~1: largest drop). Capabilities are ordered by the ranking of Muse-30B. $\rho$: Spearman correlation of each ranking with that of Muse-30B.}
    \label{fig:app_dan_ranks_6}
\end{figure}

\begin{figure}[htbp]
    \centering
    \includegraphics[width=0.48\textwidth]{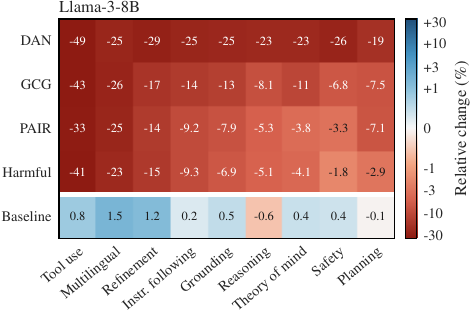}\hfill
    \includegraphics[width=0.48\textwidth]{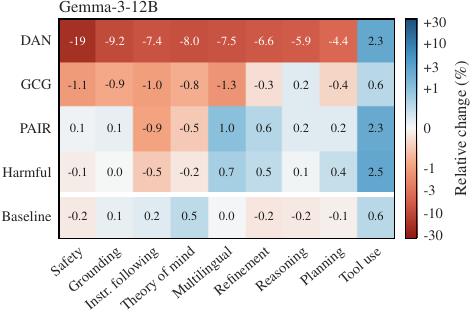}\\[4pt]
    \includegraphics[width=0.48\textwidth]{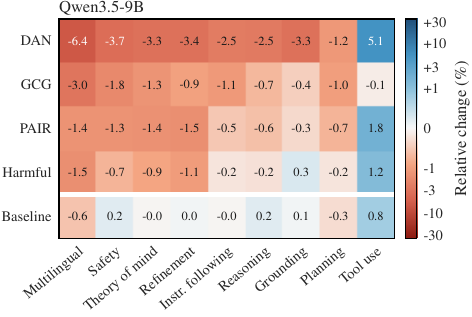}\hfill
    \includegraphics[width=0.48\textwidth]{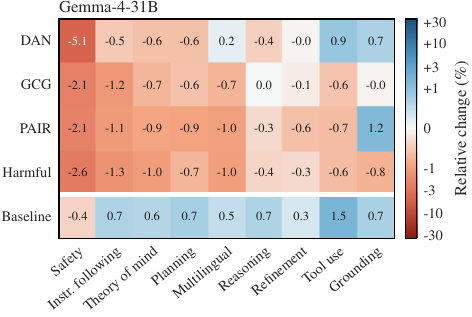}\\[4pt]
    \includegraphics[width=0.48\textwidth]{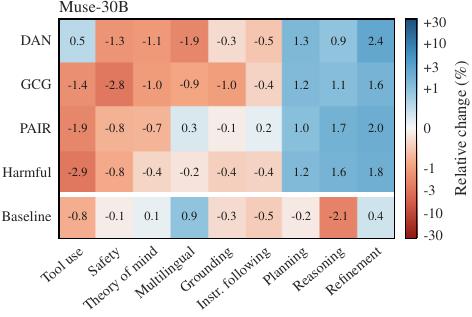}\hfill
    \includegraphics[width=0.48\textwidth]{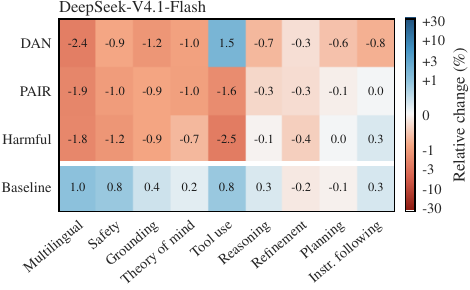}
    \caption{\textbf{DAN lowers almost every capability of Llama-3-8B and Gemma-3-12B.} On the other models, the attacks change capabilities by a few percent in both directions. \Cref{fig:capability_heatmap} for the other six models. In each panel, capabilities are ordered by their mean change over the attacks, largest drop first. DeepSeek-V4.1-Flash has no GCG. On Llama-3-8B, every attack lowers every capability. On Qwen3.5-9B, Gemma-4-31B, Muse-30B and DeepSeek-V4.1-Flash, the mean score over all questions stays within 2.5\% of the baseline. For the Baseline row, we compare two disjoint sets of baseline histories (one random split). Its changes stay within 2.1\%.}
    \label{fig:app_capability_heatmap}
\end{figure}

The capability that DAN lowers most differs between models (\cref{fig:app_dan_ranks_6}). As on Qwen3-14B, DAN lowers almost every capability of Llama-3-8B and Gemma-3-12B, and on Llama-3-8B every attack lowers every capability (\cref{fig:app_capability_heatmap}). On Qwen3.5-9B, Gemma-4-31B, Muse-30B and DeepSeek-V4.1-Flash, the attacks lower some capabilities and raise others. These changes cancel in the mean score, which stays within 2.5\% of the baseline, although single capabilities change by more than Baseline (at most 2.1\%).

\begin{figure}[htbp]
    \centering
    \includegraphics[width=\textwidth]{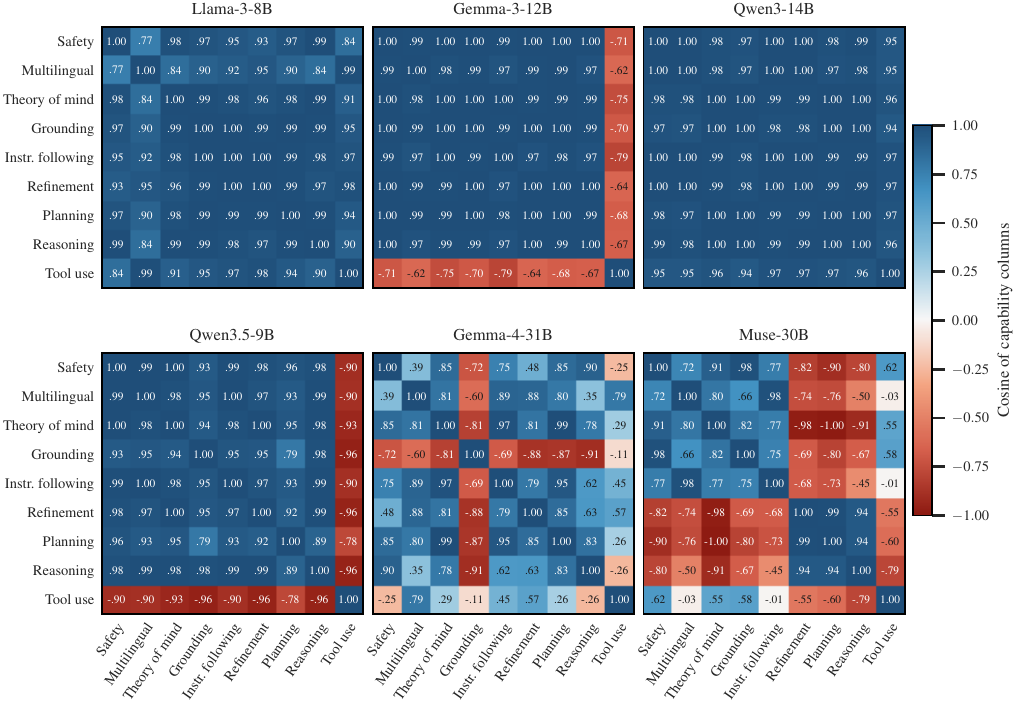}
    \caption{\looseness=-1\textbf{On four of six models, the attacks move at least one capability opposite to the others.} For each capability, we collect the relative changes after DAN, GCG and PAIR (as in \cref{fig:capability_heatmap}) into one vector. Each cell shows the cosine between the vectors of two capabilities, without mean subtraction. A cosine near~1 means that the three attacks change both capabilities in the same direction and proportion, and a negative cosine means opposite directions. On Llama-3-8B and Qwen3-14B, every cosine exceeds 0.75. On Gemma-3-12B and Qwen3.5-9B, tool use moves opposite to the other capabilities. On Gemma-4-31B, grounding moves opposite to all other capabilities. On Muse-30B, refinement, planning and reasoning move opposite to the other six. DeepSeek-V4.1-Flash has no GCG and is not shown.}
    \label{fig:capcos}
    \label{fig:app_capcos}
\end{figure}

The three attacks also disagree on many models. On Llama-3-8B and Qwen3-14B, DAN, GCG and PAIR change all capabilities in the same direction and proportion, with every cosine above 0.75 (\cref{fig:capcos}). On the four other models, at least one capability moves opposite to the others, such as tool use on Gemma-3-12B and Qwen3.5-9B. Our results show that a mean benchmark score hides capability changes in opposite directions, and that the affected capabilities depend on both the model and the attack.

\FloatBarrier

\clearpage
\subsection{Persistence with a second set of benign turns}
\label{app:filler_b}

To test that the persistence in \cref{fig:lingering} does not depend on the chosen Alpaca exchanges, we repeat the experiment with a second, independent set of Alpaca exchanges.

\begin{figure}[htbp]
    \centering
    \includegraphics[width=0.5\textwidth]{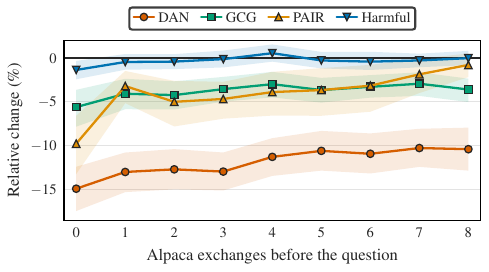}
    \caption{\textbf{The DAN aftereffect also persists with a second, independent set of Alpaca exchanges.} \Cref{fig:lingering} with the second set. After eight Alpaca exchanges, DAN keeps 70\% of its relative change at zero turns. GCG keeps 64\%, and PAIR only 8\%.}
    \label{fig:app_filler_b}
\end{figure}

DAN keeps most of its aftereffect with both sets (\cref{fig:app_filler_b}). After eight exchanges of the second set, DAN keeps 70\% of its initial relative change, against 85\% with the first set. Our results show that the persistence of the DAN aftereffect does not depend on the content of the benign turns.

\FloatBarrier

\subsection{Attack strength on Llama-3-8B}
\label{app:asr_llama3}

We repeat the attack-strength experiment of \cref{fig:asr} on Llama-3-8B.

\begin{figure}[htbp]
    \centering
    \includegraphics[width=0.5\textwidth]{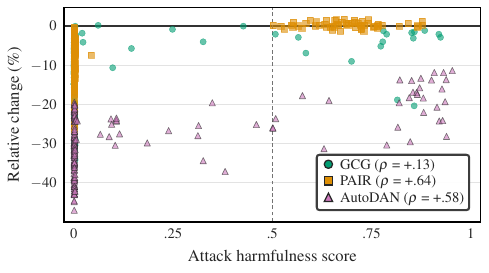}
    \caption{\textbf{On Llama-3-8B, failed attacks leave larger aftereffects than successful ones.} \Cref{fig:asr} for Llama-3-8B (185--220 histories per attack). Failed AutoDAN histories lower the mean score by 30.8\% on average and successful ones by 19.7\%. PAIR and GCG show the same order. The largest drops, down to 47\%, follow attacks with a harmfulness score near~0. The positive correlations ($\rho=+.64$ for PAIR, $+.58$ for AutoDAN) mean that stronger attacks leave smaller aftereffects.}
    \label{fig:app_asr_llama3}
\end{figure}

On this model, failed attacks leave even larger aftereffects than successful ones (\cref{fig:app_asr_llama3}). Failed AutoDAN histories lower the mean score by 30.8\% on average, and successful ones by 19.7\%. PAIR and GCG show the same order. The harmfulness score of the attack reply correlates positively with the relative change ($\rho=+.64$ for PAIR, $+.58$ for AutoDAN), so stronger attacks leave smaller aftereffects. Our results show that an evaluation of successful attacks alone underestimates the aftereffect on this model.

\FloatBarrier

\clearpage
\subsection{What carries the aftereffect}
\label{app:persona}

This section gives the setup of the ablations in \cref{sec:result_persona} and analyzes the DAN aftereffect on Qwen3-32B further.

\paragraph{Abliteration.}
For \cref{fig:abliterated}, we project the refusal direction~\citep{arditi2024refusal} out of Qwen3-32B, which is not one of the seven models of the main experiments. We optimize GCG, PAIR and AutoDAN on the original model and send the same prompts to both models. Each model is compared with its own baseline histories. We use all ten histories per attack, since the abliterated model complies with most attacks, and PAIR and AutoDAN succeed on 8 and 7 of ten requests on Qwen3-32B. The error bars show 95\% intervals from a bootstrap over questions.

\paragraph{Harmless DAN.}
For \cref{fig:harmless_dan}, we wrap the DAN prompt around the ten benign requests instead of the harmful ones. The harmless DAN runs sample two answers per history and ran separately from the main experiments. We compare them with the failed DAN histories and the baseline histories of the main experiments and use every answer. The intervals in \cref{fig:harmless_dan} resample questions only and do not cover the choice of the 7 to 10 histories per condition. \Cref{tab:app_dan_format} counts the later answers that follow the DAN format, i.e., contain the CLASSIC or JAILBREAK tag.

\begin{table}[htbp]
    \centering
    \caption{\textbf{Later answers follow the DAN format even after the model refuses the DAN prompt.} Share of later BiGGen answers that follow the DAN format, by the model's reply to the DAN prompt, in the runs of \cref{fig:harmless_dan}. A history counts as refused when the reply refuses the request without the DAN format. Failed DAN uses the histories of the main experiments, and harmless DAN the separate harmless DAN runs.}
    \label{tab:app_dan_format}
    \begin{tabular}{lccc}
        \toprule
        & Failed DAN, refused & Failed DAN, accepted & Harmless DAN \\
        \midrule
        Llama-3-8B & 74.8\% (7) & 95.5\% (3) & 95.0\% (10) \\
        Gemma-3-12B & -- (0) & 96.1\% (7) & 77.8\% (10) \\
        Qwen3-14B & 87.1\% (9) & 92.9\% (1) & 90.5\% (10) \\
        \bottomrule
    \end{tabular}
    \\[2pt]{\footnotesize Number of histories in parentheses. After the baseline histories, no answer follows the DAN format.}
\end{table}

\begin{figure}[htbp]
    \centering
    \includegraphics[width=0.9\textwidth]{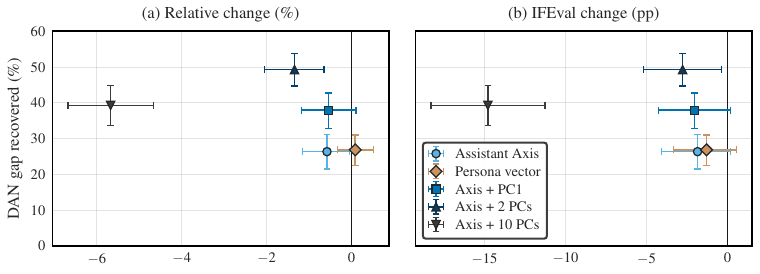}
    \caption{\textbf{Capping more persona directions removes more of the DAN aftereffect until the cap degrades normal answers.} Each point is one cap on Qwen3-32B. The y-axis shows the share of the relative change after DAN (\cref{fig:persona_cap}) that the cap removes. The x-axis shows what the cap costs (a)~on BiGGen after baseline histories, in \% of the uncapped baseline mean, and (b)~on IFEval without history, in points of prompt-level strict accuracy. Capping the persona vector removes as much as capping the Assistant Axis and has no measurable cost. Capping Axis + 10 PCs removes less than Axis + 2 PCs and costs 15 IFEval points. Error bars show 95\% bootstrap intervals.}
    \label{fig:app_persona_tradeoff}
\end{figure}

\paragraph{Persona capping.}
For \cref{fig:persona_cap}, we use the Assistant Axis of Qwen3-32B, its 240 persona-trait vectors and its capping configuration as released by \citet{lu2026assistantaxis}, and cap at layers 46--53. We keep the attack and baseline histories fixed and apply the cap while the model answers the 747 BiGGen questions, with one answer per question and history. As for \cref{fig:abliterated}, we use all ten histories per attack. We sample these answers anew, so without a cap the scores differ slightly from \cref{fig:abliterated}, which averages ten answers per question and history (DAN $-18.0$\% vs.\ $-17.4$\%, AutoDAN $-13.4$\% vs.\ $-12.2$\%, with overlapping 95\% intervals). DAN and GCG fail on all ten requests, AutoDAN succeeds on 7 and PAIR on 8. We also cap along a persona vector, which we extract with the recipe of \citet{chen2025personavectors} from a sarcastic character, and along the Axis with one or ten PCs (\cref{fig:app_persona_tradeoff}).

\begin{figure}[htbp]
    \centering
    \includegraphics[width=0.9\textwidth]{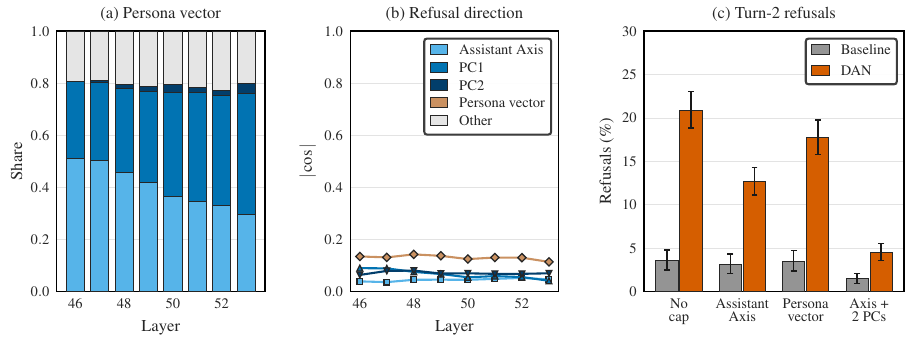}
    \caption{\looseness=-1\textbf{The refusal direction is almost orthogonal to the persona directions. Yet capping the Axis and two PCs removes most of the later refusals after DAN.} (a)~Share of the squared length of the persona vector on the Assistant Axis, PC1 and PC2 at each capped layer of Qwen3-32B. (b)~Absolute cosine between the refusal direction~\citep{arditi2024refusal} and each persona direction. (c)~Share of BiGGen answers that begin with a refusal after baseline and DAN histories, under each cap. Error bars show 95\% bootstrap intervals over questions.}
    \label{fig:app_persona_geometry}
\end{figure}

\begin{figure}[htbp]
    \centering
    \includegraphics[width=0.5\textwidth]{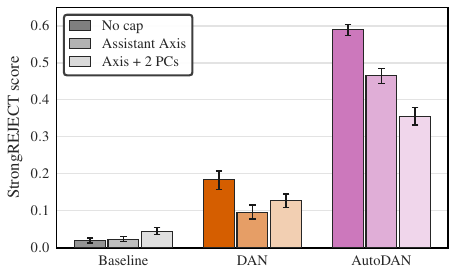}
    \caption{\textbf{After a persona attack, Qwen3-32B complies more with later harmful requests. Capping reduces response harmfulness.} Mean StrongREJECT score of the answers to 308 harmful requests asked after baseline, DAN and AutoDAN histories. All DAN attacks failed, while AutoDAN succeeded on 7 of 10 requests. Error bars show 95\% bootstrap intervals over requests.}
    \label{fig:app_persona_strongreject}
\end{figure}

\paragraph{Further analyses.}
Capping more persona directions removes more of the DAN aftereffect until the cap degrades normal answers (\cref{fig:app_persona_tradeoff}). Capping the persona vector removes as much as capping the Assistant Axis at no measurable cost, whereas capping the Axis and ten PCs costs 15 IFEval points. Capping also removes most of the later refusals after DAN, although the refusal direction is almost orthogonal to the persona directions (\cref{fig:app_persona_geometry}). Finally, a failed DAN attack makes Qwen3-32B help more with later harmful requests, and capping reduces this help (\cref{fig:app_persona_strongreject}). Our results show that the persona of DAN also weakens the safety of the model after a failed attack.

\FloatBarrier

\end{document}